\documentclass[11pt]{article}

\usepackage[preprint]{acl}

\usepackage{times}
\usepackage{latexsym}
\usepackage[T1]{fontenc}
\usepackage[utf8]{inputenc}
\usepackage{microtype}
\usepackage{inconsolata}
\usepackage{graphicx}
\usepackage{booktabs}
\usepackage{amsmath,amssymb}
\usepackage{tabularx}
\usepackage{multirow}

\graphicspath{{figs/}{figures/fig1_teaser/}}
\newcommand{\na}{--}
\newcommand{\method}{Later-Use Memory}

\title{\method{}: Attention While Watching Decides What a Streaming Video Model Keeps}

\author{
  \textbf{Rena Gao}\textsuperscript{1}\thanks{Equal contribution.}\textsuperscript{,}\thanks{Corresponding author.},
  \textbf{Yue Dai}\textsuperscript{2}\footnotemark[1],
  \textbf{Ming-Bin Chen}\textsuperscript{2}
  \\
  \textsuperscript{1}ByteDance,
  \textsuperscript{2}University of Melbourne
  \\
  \small{\texttt{renagao.0102@bytedance.com}, \texttt{yue.dai.3@student.unimelb.edu.au}, \texttt{mingbin@unimelb.edu.au}}
}

\begin{document}
\maketitle

\begin{abstract}
People remember what they see without knowing what they will later be asked.
A model watching a video stream with limited memory faces the same problem, since it must decide what to keep before any question arrives.
We ask whether a pretrained model already signals what is worth keeping through the attention it pays while watching.
We introduce \method{}, a training-free rule that scores each visual token by the attention it receives in the first few seconds after it appears, fixes that score, and keeps the highest-scoring tokens.
On LVBench, a benchmark of hour-long videos, it improves accuracy on Qwen3.5-2B and 9B by at least five percentage points over keeping a random selection of tokens and over our implementation of DeltaS at the same memory size.
Two choices make the score work.
Each token is scored only over those first few seconds, not by attention from all later frames, because attention between frames fades quickly and an accumulating score drifts towards recent tokens.
The kept tokens are also stored only in the first half of the standard attention layers, which the model mainly reads when answering.
The method helps most on questions about brief visual moments.
Compared with keeping every token on 9B, it falls short mainly on evidence from half an hour to an hour back.
These results suggest that, at least for this model family on hour-long video, a model's own attention gives a usable signal for deciding what to keep before any question arrives.
\footnote{Our code is available at \url{https://github.com/RenaGao/streaming_memory_training}.}
\end{abstract}

\section{Introduction}
\label{sec:intro}

\begin{figure*}[t]
\centering
\includegraphics[width=\textwidth]{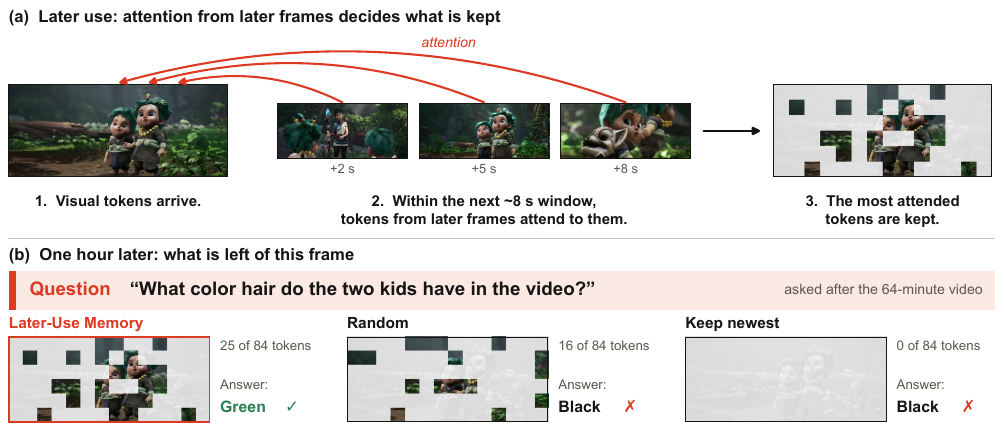}
\caption{\method{} on a 64-minute video. (a) Each grid cell is one visual token, and tokens receiving the most attention from the following frames are kept (shown in colour, with illustrative arrows). (b) Tokens still held from the same frame when the question arrives under \method{}, a random selection, and keeping only the newest tokens at the same total memory size. Details are in Appendix~\ref{app:fig}.}
\label{fig:problem}
\end{figure*}

People watch the world without knowing what they will later be asked about it.
Although human visual memory can retain thousands of images in detail~\citep{brady2008visual}, it does not preserve everything equally~\citep{chun2007interactions,isola2011memorable}.
Brain activity in the seconds while a scene is being viewed already predicts whether it will later be remembered~\citep{brewer1998making,paller2002observing}.
What is kept is thus partly decided at first glance, with no question in advance.

A model watching a video stream faces the same constraint.
Assistants on wearable devices and robots receive continuous video and may be asked many different questions under a strict memory limit~\citep{kim2025infinipotv,xu2026streamingvlm}.
In offline video question answering, the question arrives alongside the video, so the model can select the frames it needs~\citep{kim2025infinipotv,ning2026livevlm}.
In a stream, the question comes only after the relevant moment has passed.
Each second of video adds roughly a hundred visual tokens to the transformer's KV cache, so under a fixed memory size the model must decide what to keep before knowing what will be asked.
Figure~\ref{fig:problem}b illustrates this setting with a question asked at the end of a 64-minute video about a detail near the start.

Methods for choosing which tokens to keep differ in when they score a token.
Some score it on arrival, before any later frame has attended to it~\citep{kwon2026deltas}; others keep adding attention for as long as the token stays~\citep{zhang2023h2o,ning2024infmllm} or rescore the cache against the newest frames whenever it must shrink~\citep{yang2025streammem,kim2025infinipotv,ning2026livevlm} (\S\ref{sec:related}).
We take a middle course and ask whether a pretrained model already marks which visual tokens matter at first glance, in the few seconds after it sees them.
When a new frame arrives, its tokens attend back to earlier frames, weighting some tokens much more heavily than others.
We define the \emph{later use} of a visual token as the total attention it receives from subsequent frames during a fixed window after it appears, about eight seconds here (Figure~\ref{fig:problem}a).
Once that window closes, the score is fixed so that unrelated scenes later in the video cannot change it.
\method{} keeps the tokens with the highest scores without training, external models, or knowledge of the question.

We test \method{} on Qwen3.5-2B and 9B with unchanged weights, using hour-long videos from LVBench alongside two benchmarks with shorter videos or questions about recent events.
We report three findings.

\textbf{(1) Later use outperforms keeping recent tokens, random selection, and DeltaS.}
On LVBench, \method{} is at least five percentage points more accurate than a random selection and than our implementation of DeltaS~\citep{kwon2026deltas} at the same memory size on both models.
Controls with rotated answer options and with another video's memory suggest that the gain reflects video content (\S\ref{sec:main}).

\textbf{(2) Two choices make the score work: a short first-glance window and early layers.}
Scoring a token by attention from all later frames, instead of only over a short window after it appears, makes the choice of tokens worse.
Because attention between frames fades quickly, an accumulating score turns into a preference for recent tokens, a bias also documented for accumulated scores in text models~\citep{jo2024a2sf,gu2025ahakv}.
When the question arrives, the model reads stored tokens mainly in the first half of the standard attention layers, so the store belongs only in those layers (\S\ref{sec:design}).

\textbf{(3) Later use helps most with brief moments and falls short on evidence from half an hour to an hour back.}
Its lead over random selection is largest on questions about brief visual details and small on broad reasoning or recent events, which largely explains why it only matches random selection on Video-MME and OVO-Bench (\S\ref{sec:types}).
Against keeping every token on 9B, the remaining shortfall concentrates on evidence 30 to 60 minutes before the question, while older evidence is hard for the model even when no token is removed (\S\ref{sec:when}).
Adding one embedding per 30 seconds of video raises accuracy on 2B, but embeddings from another video raise it just as much, so they do not yet close this gap (\S\ref{sec:segments}).

These findings suggest that a model's own attention provides a usable, training-free signal for deciding what to keep from a long stream, while making effective use of older stored content remains the main open problem.

\section{Background and Task}
\label{sec:background}

\subsection{Streaming Question Answering with a Fixed Memory}
\label{sec:task}

We study question answering over a video stream with a memory of fixed size.
A model with unchanged weights reads the video once and in order as a sequence of \emph{chunks} $x_1, \dots, x_T$, each covering a short span of time.
After each chunk, it updates its memory via $m_t = U(m_{t-1}, x_t)$ with no further access to earlier chunks.
When a question $q$ arrives after the final chunk, the model answers from $q$ and $m_T$ alone.
Because $U$ never observes $q$, the model must commit to what it retains before knowing what will be asked.

Specifically, we bound the KV cache.
Without a bound, each standard attention layer stores one key--value \emph{entry} for every token it reads, growing linearly with video duration.
We require the cache to hold an average of at most $M$ entries per standard attention layer after every chunk, regardless of video length.
Individual layers may hold different numbers of entries as long as the layer average stays within $M$.

\subsection{Standard and Linear Attention in Hybrid Models}
\label{sec:hybrid}

The models we study, Qwen3.5-2B and 9B~\citep{qwen2026qwen352b,qwen2026qwen35}, use a hybrid architecture.
Most of their layers use gated linear attention~\citep{yang2025gateddeltanet}, compressing everything seen so far into a recurrent state of fixed size.
Every method in this paper leaves that recurrent state unchanged.
Only 6 of 24 layers in 2B and 8 of 32 layers in 9B use standard attention (called \emph{full} attention in these models), and only these layers maintain a KV cache that grows with the video.
The memory limit $M$ therefore applies to these layers, where a method must decide which visual tokens to keep.

\subsection{Related Work}
\label{sec:related}

\paragraph{Streaming video understanding.}
Many streaming systems avoid deciding in advance which long-term details to keep.
SimpleStream feeds the model only the most recent frames and matches or surpasses published systems on OVO-Bench and StreamingBench~\citep{shen2026simplestream}.
Other work trains models for recent context~\citep{xu2026streamingvlm,wu2026streamopd}, trains dedicated memory modules~\citep{zhang2024flashvstream,zeng2025streamforest}, updates model weights online~\citep{sun2025salmonns,chen2026streamttt,liu2026malow}, or stores an extensive record of the video and searches it once the question arrives~\citep{di2025rekv,chen2025streamkv,agarwal2026memstream,fan2026folio}.
We instead study a pretrained model with unchanged weights that watches a long video once under a fixed KV cache size, with no external retrieval and no access to the question until the end.

\paragraph{Scoring without later attention.}
Some methods judge a token without waiting to see how later tokens attend to it.
DeltaS scores each second of video on arrival by how much it changes the recurrent state of the linear-attention layers, assigning all tokens in that second the same score~\citep{kwon2026deltas}.
Other scores avoid observed attention altogether, relying on key and value norms~\citep{devoto2024l2norm,park2025keydiff} or predicted future attention~\citep{devoto2025expected}.
Some video methods compress visual tokens before they enter the language model~\citep{chen2026streamingtom} or summarise older tokens instead of selecting among them~\citep{minh2026protokv,niu2026videomemcomp}.

\paragraph{Accumulating attention.}
In language modelling, the attention a token receives is a common proxy for its importance~\citep{liu2023scissorhands}.
H2O sums all attention a token has received so far and keeps the highest-scoring tokens alongside recent ones~\citep{zhang2023h2o}, and Inf-MLLM accumulates attention across text and video while normalising sums to reduce early-token bias~\citep{ning2024infmllm}.
Such running sums do not compare tokens arriving at different times on equal terms~\citep{jo2024a2sf,gu2025ahakv,chen2024nacl}.
Forgetting factors and rescaling reduce this drift, but still do not score every token over the same span.
\method{} also sums attention, but only over the same short window after each token appears.

\paragraph{Rescoring against the newest tokens.}
Other methods rescore the cache each time it must shrink, using attention from the newest tokens, such as the last token in TOVA~\citep{oren2024tova} or the end of the prompt in SnapKV, where the question usually sits~\citep{li2024snapkv}.
Without the question, streaming video methods must supply a substitute query.
StreamMem uses the fixed text of the chat template~\citep{yang2025streammem}, HERMES combines attention from a generic prompt with a preference for recent tokens~\citep{zhang2026hermes}, and InfiniPot-V removes temporally redundant tokens and keeps entries with large value norms~\citep{kim2025infinipotv}.
Closest to later use, LiveVLM scores cached tokens by the attention they receive from the newest visual tokens each time the cache is reduced, and searches the cache again once the question arrives~\citep{ning2026livevlm}.
Because attention between frames fades with time (\S\ref{sec:window}), rescoring against the current scene can make earlier details appear redundant and remove them permanently, even though the final question may ask about any earlier moment.
The LiveVLM authors observe this tendency and spread kept tokens across time to counter it.

\paragraph{Where tokens are stored.}
Memory demand also varies across layers.
PyramidKV allocates larger caches to lower layers~\citep{cai2024pyramidkv}, LightTransfer identifies layers that attend almost exclusively to initial or recent tokens~\citep{zhang2025lighttransfer}, and for video HERMES treats shallow layers as short-term memory and deep layers as long-term memory~\citep{zhang2026hermes}.

\section{\method{}}
\label{sec:method}

\begin{figure}[t]
\centering
\includegraphics[width=\columnwidth]{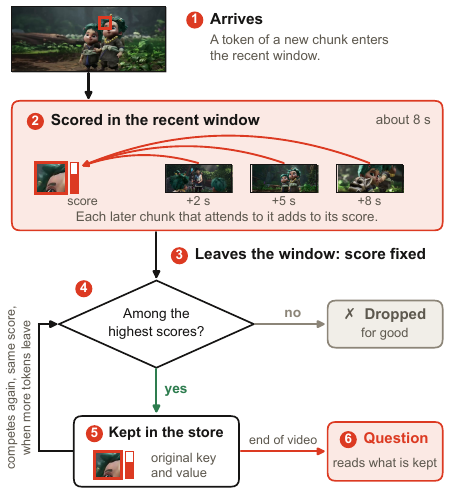}
\caption{Life cycle of a single visual token. Its score is fixed upon leaving the recent window, and every later decision about which tokens to remove uses that fixed score. The highlighted token is one kept in Figure~\ref{fig:problem}b, with illustrative arrows and score bars.}
\label{fig:lifecycle}
\end{figure}

\method{} defines the memory update $U$ in \S\ref{sec:task}.
It scores the tokens of each chunk by the attention they receive from the chunks that immediately follow and retains the highest-scoring entries (Figure~\ref{fig:lifecycle}).
The scoring rule applies to any attention layer with a KV cache and requires neither training nor the question.
We test the specific design choices, including observation window length, layer allocation, and read behaviour, in \S\ref{sec:design}.

\begin{figure}[t]
\centering
\includegraphics[width=\columnwidth]{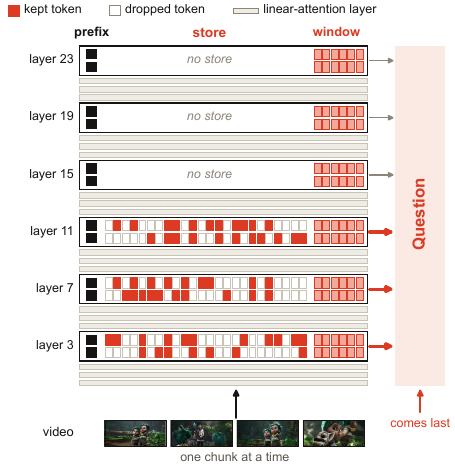}
\caption{Storage layout of \method{} in Qwen3.5-2B, ordered from the first layer (bottom) to the last. Boxes represent standard attention layers, with one row per KV head. Only the early half holds a store, using the memory freed by the late half. Thick arrows indicate where the question mainly reads stored tokens (\S\ref{sec:where}). Not to scale.}
\label{fig:arch}
\end{figure}

\paragraph{Scoring by later use.}
When chunk $k$ arrives, its tokens attend to earlier chunks already in the cache.
We treat these attention weights as evidence of which earlier visual tokens remain useful for interpreting the ongoing stream.
For an earlier token $j$ in layer $\ell$ and KV head $g$ (the group of query heads sharing one key--value head), its score sums the attention weights directed to $j$:
\begin{equation}
u^{\ell,g}_j = \sum_{k \in W(j)} \sum_{i \in C_k} \sum_{h \in g} \mathrm{softmax}\!\left(\frac{(q^{\ell}_{i,h})^{\top} K^{\ell,g}_k}{\sqrt{d}}\right)_{\!j}
\label{eq:score}
\end{equation}
Here $W(j)$ is the set of subsequent chunks that score $j$, $C_k$ is the set of tokens in chunk $k$, $q^{\ell}_{i,h}$ is the query vector of token $i$ in head $h$, $K^{\ell,g}_k$ holds all keys in the cache once chunk $k$ is appended, and $d$ is the head dimension.
A chunk never scores its own tokens.

\paragraph{Equal observation window.}
Two cache regions are always kept, the initial text prompt (\emph{prefix}) and the most recent chunks (\emph{recent window}).
Following \citet{kwon2026deltas}, the recent window holds up to 1,024 tokens, corresponding to eight chunks (roughly eight seconds).
Whenever a new chunk exceeds this limit, the oldest chunk exits the window.
A token accumulates score only while inside the recent window, so $W(j)$ consists of the chunks arriving during that span and every token is evaluated over roughly the same number of subsequent chunks regardless of when it appeared.
Once a token leaves the window, its score is fixed permanently.

Fixing the score prevents the removal step from judging earlier tokens by their relevance to the current scene, preserving details from past parts of the video that the final question may ask about.
The trade-off is that a token whose significance emerges only much later cannot gain score after exiting the window.

\paragraph{Early-layer storage.}
Tokens exiting the recent window either enter the \emph{store} of older memories or are discarded.
Because the question reads stored entries mainly in the first half of the standard attention layers (\S\ref{sec:where}), only those early layers maintain a store.
The remaining standard attention layers keep only the prefix and recent window, reallocating their unused capacity to the early half.
Given prefix length $p$ and recent window length $r$, each early layer holds up to $2(M-p-r)$ stored entries, keeping the average across all standard attention layers within $M$ (Figure~\ref{fig:arch}).

\paragraph{Removing and reading tokens.}
Each time a chunk leaves the window, its tokens compete with entries already in the store.
Every early layer and KV head independently keeps the entries with the highest fixed scores and discards the rest.
Each stored entry keeps the token's original key, value, and positional index without merging.
At query time, the model attends over the cache normally, using later-use scores only to decide what to keep rather than to reweight attention (\S\ref{sec:other}).

\section{Experimental Settings}
\label{sec:setup}

\subsection{Models and Memory}
We evaluate Qwen3.5-2B and Qwen3.5-9B with their weights unchanged (\S\ref{sec:hybrid}).
Following \citet{kwon2026deltas}, we sample two frames per second in one-second chunks of 98--112 visual tokens, use a 1,024-token recent window, and set $M=8{,}192$ unless stated otherwise.
Each early store layer therefore holds roughly 15,300 entries (slightly over two minutes of video), whereas an hour of video exceeds 350,000 visual tokens.
Scores are computed in a separate pass from the model's queries and keys, as in Eq.~(\ref{eq:score}), without a causal mask within the new chunk.

\subsection{Baselines}
\emph{Recent} retains only the newest tokens, \emph{Random} assigns each token a single fixed random score and retains the highest, and \emph{DeltaS}~\citep{kwon2026deltas} retains tokens that cause the largest state change in the linear-attention layers.
We use our own implementation of DeltaS with its original all-layer layout split across four temporal segments.
On 2B, Recent and Random use the early-layer layout of \method{} so that only the scoring rule differs.
The 9B baselines come from an earlier pipeline with an all-layer store and a single ranking shared across layers and heads.
We also include \emph{Full KV} (every token kept, no memory limit) and \emph{No video} (question only).

\subsection{Benchmarks and Evaluation}
Our primary benchmark is LVBench~\citep{wang2025lvbench}, which contains 1,549 multiple-choice questions across 103 videos of 30--140 minutes, with questions asked at the end of each video.
Appendix~\ref{app:other} additionally evaluates Video-MME without subtitles (2,700 questions)~\citep{fu2024videomme} and the backward and real-time subsets of OVO-Bench (1,468 mid-stream questions)~\citep{li2025ovobench}.
We report multiple-choice accuracy from the highest-scoring option letter.
Because models often favour a fixed option position regardless of content, we also check the main 2B comparisons averaged across all four cyclic option permutations.
Accuracy differences are paired by question within the same run unless noted, since separate runs of identical settings vary by roughly one point.
We compute 95\% confidence intervals via video-level bootstrapping (10,000 resamples for 2B and 2,000 for 9B).
LVBench also annotates when the evidence for each answer appears, allowing us to group questions by how long before the question that evidence ends.

\section{Results and Analysis}
\label{sec:results}

\subsection{Main Results on LVBench}
\label{sec:main}

On hour-long LVBench videos, later-use scoring outperforms content-blind rules and DeltaS at the same memory size (Table~\ref{tab:lvbench}).
On 2B, \method{} reaches 44.6\% accuracy, beating Recent by 11.7 points, Random by 5.1 points, and our implementation of DeltaS by 5.7 points.
On 9B, it reaches 56.4\%, ahead of DeltaS (47.8\%) and Random (45.8\%), while published baselines reported by \citet{kwon2026deltas} under the same model and memory size score lower still (Appendix~\ref{app:reported}).

\begin{table}[t]
\centering
\small
\setlength{\tabcolsep}{4pt}
\begin{tabular}{llccc}
\toprule
Method & Layout & 2B & $\Delta$ (2B) & 9B \\
\midrule
\emph{Full KV} & \na & \emph{37.6} & +6.6$^{\dagger a}$ & \emph{59.6} \\
\emph{No video} & \na & \emph{24.6} & +20.0$^\dagger$ & \na \\
\midrule
Recent & early/all & 32.9 & +11.7$^\dagger$ & 38.3 \\
Random & early/all & 39.5 & +5.1$^\dagger$ & 45.8 \\
DeltaS & all/all & 38.7 & +5.7$^{\dagger a}$ & 47.8 \\
Later-use score & all/all & 43.6 & +1.0 & 54.4 \\
\textbf{\method{}} & early/early & \textbf{44.6} & ref. & \textbf{56.4} \\
\bottomrule
\end{tabular}
\caption{LVBench accuracy (\%) at $M{=}8{,}192$. Layout indicates which layers hold the store (2B/9B). $\Delta$ gives \method{} minus each row on 2B in percentage points, paired within one job (so it can differ slightly from subtracting the 2B column). $^\dagger$95\% bootstrap interval excludes zero. $^a$Paired with \method{} run in that baseline's own job (44.3\% for Full KV, 44.4\% for DeltaS). The 9B column combines several jobs and is not paired; paired 9B differences are given in the text and Table~\ref{tab:lvbench_full}.}
\label{tab:lvbench}
\end{table}

The scoring rule itself, not the layer layout, drives most of this gain.
When both methods store tokens in all standard attention layers, replacing DeltaS with later-use scoring adds 5.2 points on 2B and 6.7 points on 9B.
Holding the early-layer layout fixed on 2B still gives later use a 3.2-point lead over DeltaS (Appendix~\ref{app:intervals}).

Two controls check whether this gain comes from video content rather than a shift in option-position bias.
Multiple-choice models often fall back on the first option when uncertain, so a method could appear more accurate simply by doing so less.
\method{} does the opposite on 2B, picking the first option more often than Random (51.9\% versus 42.5\%), yet it stays 4.4 points ahead when averaged over all four option orders.
On 9B, replacing a video's stored tokens with another video's memory drops accuracy by 21.8 points (using an earlier 9B store), suggesting that the kept tokens carry video-specific evidence.

\subsection{What Makes the Score Work}
\label{sec:design}

\paragraph{Fixing the score after a short window.}
\label{sec:window}
Scoring a token beyond its first few seconds makes the choice of tokens much worse (Table~\ref{tab:design}).
Continuing to add attention while a token remains in the cache and dividing by its age loses 12.4 points on 2B and 9.0 on 9B, and applying a 300-second half-life still loses 5.7 and 2.3 points.
The cause is rapid attention decay.
A token receives about 0.11 of its window score per second inside the window, but only 0.008 per second over the next 20 minutes.
Dividing by age therefore fills the cache with newly arrived tokens.
In an earlier 9B store, the median age of kept tokens at video end falls from 29 minutes to 2 minutes (Appendix~\ref{app:design}), while on 2B first-option fallback rises from 51.5\% to 79.7\%.
Even when fixed, the score shows only a 0.325 rank correlation with attention over the next 20 minutes on 9B, which suggests that it acts as a first-glance filter rather than a long-term forecast.
We did not test the opposite end, scoring a token on arrival alone, or other window lengths (Limitations).

\begin{table}[t]
\centering
\small
\setlength{\tabcolsep}{4pt}
\begin{tabular}{lcc}
\toprule
Change from \method{} & 2B & 9B \\
\midrule
\multicolumn{3}{l}{\emph{Score}} \\
\quad keeps accumulating, divided by age & $-$12.4$^\dagger$ & $-$9.0$^\dagger$$^a$ \\
\quad same, with a 300-s half-life & $-$5.7$^\dagger$ & $-$2.3$^\dagger$$^a$ \\
\quad also added to attention when reading & $-$3.6$^\dagger$ & \na \\
\midrule
\multicolumn{3}{l}{\emph{Layers} (first two rows: vs.\ store in all layers)} \\
\quad early layers hidden from question$^b$ & $-$14.8$^\dagger$ & $-$20.3$^\dagger$ \\
\quad late layers hidden from question$^b$ & +1.9$^\dagger$ & 0.0 \\
\quad store in all layers & $-$1.0 & $-$1.6$^\dagger$ \\
\quad store only in late layers & $-$17.0$^\dagger$ & \na \\
\midrule
\multicolumn{3}{l}{\emph{Selection and memory size}} \\
\quad one selection for all layers and heads & +0.2 & +0.5 \\
\quad $M=4{,}096$ & $-$0.1 & \na \\
\quad $M=2{,}048$ & $-$2.5$^\dagger$ & \na \\
\bottomrule
\end{tabular}
\caption{Paired LVBench accuracy differences (points) when changing one component of \method{}. $^\dagger$95\% bootstrap interval excludes zero. $^a$Earlier 9B store. $^b$Relative to an unmasked all-layer store, not to \method{}. \na: run on 2B only. Full intervals appear in Table~\ref{tab:design_full}.}
\label{tab:design}
\end{table}

\paragraph{Storing tokens in the early layers.}
\label{sec:where}
When tokens are stored across every standard attention layer, blocking the question from reading the early half drops accuracy by 14.8 points on 2B and 20.3 on 9B, whereas blocking the late half does not lower accuracy (Table~\ref{tab:design}).
Placing the store only in the late layers loses 17.0 points on 2B.
Moving the late layers' share of memory to the early half therefore doubles early capacity within the same memory, adding 1.6 points on 9B and 1.0 point on 2B (not significant on 2B).

\paragraph{Simpler choices suffice elsewhere.}
\label{sec:other}
Other architectural tweaks do not help (Table~\ref{tab:design} and Appendix~\ref{app:design}).
Using the later-use score as an attention bias during answering loses 3.6 points on 2B, sharing a single token ranking across all layers and KV heads matches per-head selection, and merging similar tokens on 9B (earlier store) leaves accuracy unchanged.
On 2B, halving the memory size to $M{=}4{,}096$ leaves accuracy unchanged, while a quarter of the memory costs 2.5 points.

\subsection{Where Later-Use Memory Helps and Where It Falls Short}
\label{sec:types}
\label{sec:when}

\paragraph{Brief details versus broad questions.}
Across benchmarks, \method{} only matches Random overall on OVO-Bench, which mainly targets recent frames, and on Video-MME (Appendix~\ref{app:other}).
Video duration alone does not explain this split.
On 30--60 minute videos, \method{} beats Random by 5.9 points on LVBench but by only a non-significant 1.6 points on Video-MME (Table~\ref{tab:when}).
Breaking both benchmarks down by question type suggests much of the reason (Table~\ref{tab:types}).
On LVBench, gains over Random peak on key information retrieval (+11.7 points), remain clear on entity and event questions, and disappear on reasoning, summarization, temporal grounding, and evidence lasting over ten minutes.
Long Video-MME consists mostly of reasoning and synopsis questions (76\%), where later use gains little, whereas on its brief-detail questions (object recognition, counting, attributes, and on-screen text) it leads Random by 5.8 points, matching LVBench.
Later use therefore helps most when an answer hinges on a brief visual moment that random selection is likely to miss.

\begin{table}[t]
\centering
\small
\setlength{\tabcolsep}{3pt}
\begin{tabular}{llrc}
\toprule
Benchmark & Question type & $n$ & $\Delta$ vs. \\
 & & & Random \\
\midrule
LVBench & key information retrieval & 196 & \textbf{+11.7}$^\dagger$ \\
 & entity recognition & 560 & +4.2$^\dagger$ \\
 & event understanding & 526 & +3.7$^\dagger$ \\
 & reasoning & 147 & +2.2 \\
 & summarization & 55 & +0.9 \\
 & temporal grounding & 65 & $-$2.3 \\
 & \emph{all questions} & \emph{1,549} & \emph{+4.4}$^\dagger$ \\
\midrule
Video-MME & brief details & 143 & \textbf{+5.8}$^\dagger$ \\
(long) & reasoning and synopsis & 685 & +1.4 \\
\bottomrule
\end{tabular}
\caption{Lead of \method{} over Random on 2B (points, averaged over four option orders). $^\dagger$95\% bootstrap interval excludes zero. The Video-MME groups (828 of 900 long questions) were formed after inspecting LVBench, and Video-MME used a slightly smaller store (Table~\ref{tab:vmme}). Evidence-span splits and intervals appear in Table~\ref{tab:types_full}.}
\label{tab:types}
\end{table}

\paragraph{Evidence age and the 30--60 minute gap.}
Comparing \method{} against Full KV on 9B by how long before the question the annotated evidence ends shows where token removal loses information (Table~\ref{tab:age}).
Within 30 minutes of the question, \method{} stays within two points of Full KV, aided by the early-layer layout whose gains fall in this range.
The shortfall concentrates 30 to 60 minutes before the question, where Full KV leads by 7.0 points across all video lengths and short evidence spans.
Beyond an hour, both settings answer roughly 55\% of questions, suggesting that 9B struggles to use hour-old material even when nothing is removed.

\begin{table}[t]
\centering
\small
\setlength{\tabcolsep}{3pt}
\begin{tabular}{lccc}
\toprule
Evidence ends & $n$ & Full KV & Early $-$ \\
before question & & $-$ \method{} & all layers \\
\midrule
$<$10 min & 276 & +1.1 & +2.9 \\
10--30 min & 447 & +1.8 & +4.0$^\dagger$ \\
30--60 min & 487 & \textbf{+7.0}$^\dagger$ & $-$1.0 \\
$>$60 min & 335 & +0.3 & +1.2 \\
\midrule
all & 1,549 & +3.1$^\dagger$ & +1.6$^\dagger$ \\
\bottomrule
\end{tabular}
\caption{Paired 9B accuracy differences on LVBench (points) stratified by how long before the question the annotated evidence ends. $n$ is for the early-layer comparison; Full KV ran in a separate job and covers 1,533 questions. $^\dagger$95\% bootstrap interval excludes zero. Intervals and per-column counts appear in Table~\ref{tab:age_full}.}
\label{tab:age}
\end{table}

We use 9B as the Full KV reference because on 2B, keeping every token is 6.6 points less accurate than \method{} on LVBench (Appendix~\ref{app:size}).
On long Video-MME videos, 2B with Full KV picks the first option for 48\% of questions, even though that option is correct only a quarter of the time.

\subsection{Probing Older Evidence with Segment Embeddings}
\label{sec:segments}

Because each store layer holds slightly over two minutes of tokens, older parts of an hour-long stream are kept sparsely.
To test whether coarse coverage recovers missed evidence, we add one \emph{segment embedding} per 30 seconds of video on 2B using WeMM-Embedding-2B~\citep{tencent2026wemm}, projected into ten cache entries within the same memory size $M$ via a projector and adapters trained on external video data (Appendix~\ref{app:segments}).

Although adding segment embeddings raises 2B LVBench accuracy from 45.1\% to 51.5\%, a video-swap control shows that the gain does not come from their visual content.
Writing another video's embeddings into the exact same cache slots reaches 51.6\%, staying within one point of the video's own embeddings at every evidence age.
Both versions trigger the same drop in first-option answers, from 50.5\% down to 28.9\% (own) and 29.2\% (swapped).
This content-independent gain survives on the 1,235 questions held out from selecting the fusion weight (+6.2 points) and when averaged over four option orders (+5.7 points, Appendix~\ref{app:intervals}), so option rotation alone cannot separate reading the video from a shift in response bias.

The embeddings do carry information, but the full system does not use it.
When 2B is given only the single embedding covering the annotated evidence (without the trained fusion weight), it answers 39.2\% of a 314-question subset compared with 25.8\% from the question alone.
Yet on the 52 questions answered by that single embedding and missed by the token store, the full system recovers 23 with the video's own embeddings and 22 with another video's.

\paragraph{Keeping evidence versus using it.}
Taken together, the 9B age breakdown and 2B embedding probe separate two distinct challenges for long-video memory.
First, on 9B, \method{} falls short mainly on evidence 30 to 60 minutes back.
Because later-use scores do not depend on token age, checking whether those evidence tokens survive in the cache until video end would distinguish storage loss from read-time interference.
Second, on 2B, a single segment embedding holds usable content that the full system does not use, and 2B is sensitive to the length and structure of its cache.
Helping the question find older stored content may therefore matter as much as deciding what to store, and whether segment embeddings help on 9B remains open.

\section{Conclusion}

We asked whether a model with unchanged weights can watch a video stream and decide what to keep before any question arrives.
\method{} scores each visual token by the attention it receives over the next few seconds, fixes that score, and stores the highest-scoring tokens in the early standard attention layers where the question reads them.
Without training, it outperforms keeping the newest tokens, keeping a random selection, and our implementation of DeltaS on hour-long LVBench videos for Qwen3.5-2B and 9B.
It helps most on questions about brief moments, and its remaining gap to keeping every token lies in evidence from half an hour to an hour back.
Preserving such mid-range evidence, and helping the question use older content once it is kept, are the next problems to solve.

\section*{Limitations}

First, our main findings rest on LVBench, where the window and layer layout were also chosen.
On Video-MME and OVO-Bench, \method{} does not reliably beat a random selection overall, so its gains depend on question type rather than video length alone.

Second, our baseline coverage is incomplete.
We do not evaluate LiveVLM, whose scoring signal is closest to later use.
In addition, DeltaS relies on our own implementation, and the StreamMem, InfiniPot-V, and HERMES scores are copied from the DeltaS paper rather than rerun in our pipeline.

Third, we evaluate only hybrid Qwen3.5 models whose linear-attention layers maintain a fixed-size state.
Whether later-use scoring and early-layer read dominance hold in purely standard-attention transformers remains open, and the segment-embedding probe was tested on 2B only.

Fourth, several experimental variables remain unmeasured.
We kept the 1,024-token window from prior work without sweeping its length or comparing it with scoring on arrival alone, evaluated most settings in a single run, did not run 9B on Video-MME, and report no latency or memory-overhead measurements.
Several 9B comparisons, including Full KV, combine separate jobs that can vary by roughly one point.

Finally, our evidence-age analysis and single-embedding diagnostic rely on human span annotations that are coarse for long events.
As a ranking signal, later-use scoring acts as a coarse filter.
On 9B, 29.5\% of annotated evidence tokens fall in the top fifth of scores against 20\% by chance (20 videos), yet among the tokens already kept the score barely separates evidence from other tokens (area under the ROC curve 0.53, 5 videos).

\section*{Ethical Considerations}

All experiments use public benchmarks under their respective licences.
Persistent memory systems for continuous video streams raise clear privacy risks regarding bystander consent, retention duration, and reliable deletion of stored representations.

\bibliography{custom}

\appendix

\section{Details of Figure~\ref{fig:problem}}
\label{app:fig}
Figure~\ref{fig:problem} illustrates Qwen3.5-2B on a 64-minute LVBench video with an eight-second recent window.
Each grid cell represents one visual token, coloured if at least one of the six early KV heads (three layers, two heads each) still holds it at video end.
All three rules share the same total memory size and allocate it differently across the stream.
This frame and question were selected to illustrate which parts of a frame are kept rather than to explain answer correctness.
Over the 18 sampled seconds around this frame, random selection actually keeps more tokens (251 versus 171), and ``Black'' is also the model's answer without any video input.

\section{Main Results with Confidence Intervals}
\label{app:intervals}
Tables~\ref{tab:lvbench_full}--\ref{tab:types_full} expand the main-text results with 95\% video-level bootstrap intervals, question counts, and job-level notes.
Intervals for paired differences cited only in the text are as follows.
Replacing DeltaS with the later-use score in identical layers adds +5.2 [+3.1, +7.3] on 2B (all layers), +3.2 [+1.1, +5.2] on 2B (early layers), and +6.7 [+4.4, +8.8] on 9B (all layers).
Averaged across four option orders on 2B, \method{} leads Random by +4.4 [+2.9, +6.0].
Swapping in another video's memory on 9B (earlier store) changes accuracy by $-$21.8 [$-$24.6, $-$19.1].
Reallocating late-layer capacity to early layers at $M=4{,}096$ on 2B adds +1.8 [+0.5, +3.2].
In the 2B segment-embedding probe (\S\ref{sec:segments}), the gain on the 1,235 held-out questions is +6.2 [+3.8, +8.6].
Averaged over four option orders, that gain is +5.7 [+4.4, +7.1] on all 1,549 questions and +5.7 [+4.1, +7.3] on the held-out subset.
In a second run, 181 of the 209 questions corrected by the segment embeddings remain corrected.

\begin{table*}[t]
\centering
\small
\begin{tabular}{llccc}
\toprule
Method & Layout (2B/9B) & 2B & $\Delta$ \method{} $-$ row (2B) & 9B \\
\midrule
\emph{Full KV (no limit)} & \na & \emph{37.6}$^a$ & +6.6 [+4.1, +9.3]$^a$ & \emph{59.6}$^c$ \\
\emph{No video} & \na & \emph{24.6} & +20.0 [+16.8, +23.4] & \na \\
\midrule
Recent & early/all & 32.9 & +11.7 [+9.1, +14.5] & 38.3 \\
Random & early/all & 39.5 & +5.1 [+3.0, +7.2] & 45.8$^d$ \\
DeltaS (reimpl.) & all/all & 38.7$^b$ & +5.7 [+3.6, +7.9]$^b$ & 47.8 \\
\midrule
Later-use score, all layers & all/all & 43.6 & +1.0 [$-$0.6, +2.6] & 54.4$^f$ \\
\textbf{\method{}} & early/early & \textbf{44.6} & ref. & \textbf{56.4}$^e$ \\
\bottomrule
\end{tabular}
\caption{Expanded Table~\ref{tab:lvbench} with 95\% bootstrap intervals and job notes on LVBench (1,549 questions, accuracy \%, $M{=}8{,}192$). $^a$Separate job where \method{} scores 44.3\%. $^b$Separate job where \method{} scores 44.4\%. $^c$1,533 questions. $^d$All-layer store on 9B (early-layer layout on 2B). $^e$Separate job where the all-layer per-head store scores 54.8\% (+1.6 [+0.2, +3.1]). $^f$Shared ranking across all layers and heads (per-head selection on 2B). 9B rows combine several jobs.}
\label{tab:lvbench_full}
\end{table*}

\begin{table*}[t]
\centering
\small
\setlength{\tabcolsep}{8pt}
\begin{tabular}{lcc}
\toprule
Change from \method{} & $\Delta$ 2B & $\Delta$ 9B \\
\midrule
\multicolumn{3}{l}{\emph{Score}} \\
\quad keeps accumulating while kept, divided by age & $-$12.4 [$-$15.2, $-$9.8] & $-$9.0 [$-$11.2, $-$6.7]$^a$ \\
\quad keeps accumulating, older attention fades (half-life 300\,s) & $-$5.7 [$-$7.7, $-$3.7] & $-$2.3 [$-$4.1, $-$0.5]$^a$ \\
\quad also added to attention when reading & $-$3.6 [$-$5.2, $-$1.8] & \na \\
\midrule
\multicolumn{3}{l}{\emph{Layers}} \\
\quad question cannot read the store in early layers$^b$ & $-$14.8 [$-$17.4, $-$12.4] & $-$20.3 [$-$23.1, $-$17.4] \\
\quad question cannot read the store in late layers$^b$ & +1.9 [+0.7, +3.0] & +0.0 [$-$0.7, +0.7] \\
\quad store in all layers & $-$1.0 [$-$2.6, +0.6] & $-$1.6 [$-$3.1, $-$0.2] \\
\quad store only in late layers & $-$17.0 [$-$20.1, $-$14.1] & \na \\
\midrule
\multicolumn{3}{l}{\emph{Selection and memory size}} \\
\quad one selection for all layers and heads & +0.2 [$-$1.2, +1.6] & +0.5 [$-$1.4, +2.3]$^c$ \\
\quad $M=4{,}096$ & $-$0.1 [$-$1.6, +1.4] & \na \\
\quad $M=2{,}048$ & $-$2.5 [$-$4.6, $-$0.4] & \na \\
\bottomrule
\end{tabular}
\caption{Expanded Table~\ref{tab:design} with 95\% bootstrap intervals on LVBench (accuracy difference in points from \method{}). Each 2B row is paired with \method{} within one job. $^a$Earlier 9B store with similarity grouping. $^b$All-layer store with one half masked from the question, compared against the unmasked all-layer store. $^c$All-layer store, with 20 of 103 videos from an earlier run.}
\label{tab:design_full}
\end{table*}

\begin{table*}[t]
\centering
\small
\setlength{\tabcolsep}{8pt}
\begin{tabular}{lcc}
\toprule
Evidence ends & 9B Full KV & 9B Early layers \\
before question & $-$ \method{} & $-$ all layers \\
\midrule
less than 10 min & +1.1 [$-$3.3, +5.5] & +2.9 [+0.0, +5.8] \\
10--30 min & +1.8 [$-$1.3, +4.9] & +4.0 [+1.8, +6.5] \\
30--60 min & \textbf{+7.0} [+3.5, +10.7] & $-$1.0 [$-$3.3, +1.2] \\
more than 60 min & +0.3 [$-$4.3, +5.0] & +1.2 [$-$1.8, +4.2] \\
\midrule
all questions & +3.1 [+1.2, +5.0] & +1.6 [+0.2, +3.1] \\
\bottomrule
\end{tabular}
\caption{Expanded Table~\ref{tab:age} with 95\% bootstrap intervals and question counts on LVBench (9B, points). Question counts per row are 273, 447, 486, 323, and 1,533 in the first column (where Full KV ran in a separate job), and 276, 447, 487, 335, and 1,549 in the second. Four questions without a usable evidence end time appear only in the final row.}
\label{tab:age_full}
\end{table*}

\begin{table*}[t]
\centering
\small
\begin{tabular}{llcc}
\toprule
Benchmark & Question subset & $n$ & \method{} $-$ Random \\
\midrule
LVBench & key information retrieval & 196 & +11.7 [+6.2, +17.5] \\
 & entity recognition & 560 & +4.2 [+1.7, +6.9] \\
 & event understanding & 526 & +3.7 [+1.2, +6.2] \\
 & reasoning & 147 & +2.2 [$-$1.9, +6.3] \\
 & summarization & 55 & +0.9 [$-$3.2, +5.0] \\
 & temporal grounding & 65 & $-$2.3 [$-$7.3, +2.7] \\
\cmidrule(lr){2-4}
 & evidence span up to 10 s & 641 & +5.5 [+2.8, +8.4] \\
 & evidence span 10--60 s & 468 & +3.0 [+0.6, +5.6] \\
 & evidence span 1--10 min & 260 & +5.4 [+1.7, +9.2] \\
 & evidence span over 10 min & 165 & +1.8 [$-$0.8, +4.5] \\
\midrule
Video-MME, long & brief details (object recognition, counting, attributes, OCR) & 143 & +5.8 [+1.2, +10.3] \\
 & reasoning and synopsis & 685 & +1.4 [$-$0.3, +3.1] \\
\bottomrule
\end{tabular}
\caption{Lead of \method{} over random selection by question type and evidence span (2B, points, averaged over four option orders with 95\% intervals). The evidence-span rows cover 1,534 LVBench questions, and the two Video-MME groups (formed after inspecting LVBench) cover 828 of the 900 long questions.}
\label{tab:types_full}
\end{table*}

\section{Other Benchmarks}
\label{app:other}
On Video-MME (Table~\ref{tab:vmme}), \method{} leads Recent on medium and long videos and ties on short ones, while remaining within the confidence interval of Random across every duration and of DeltaS on short and long videos.
On OVO-Bench, questions primarily target recent frames, so keeping the newest tokens suffices.
Table~\ref{tab:when} relates these accuracy differences to the ratio between stream length and store capacity.
This ratio predicts when recency fails, as all rules tie when the stream fits and Recent falls behind once capacity is exceeded.
It does not predict when later-use scoring beats Random.
At identical stream-to-capacity ratios (12--25), \method{} leads on 30--60 minute LVBench videos but not on long Video-MME videos, and its lead on LVBench does not grow monotonically with duration.

\begin{table*}[t]
\centering
\small
\setlength{\tabcolsep}{7pt}
\begin{tabular}{lcccc}
\toprule
Method & All & Long & Medium & Short \\
\midrule
\emph{Full KV (no limit)} & \emph{59.2} & \emph{41.6} & \emph{62.7} & \emph{73.3} \\
\midrule
Recent & 56.1 & 41.9 & 52.9 & 73.7 \\
Random & 61.2 & 46.6 & 63.4 & 73.7 \\
DeltaS (reimpl.) & 60.1 & 47.2 & 60.1 & 73.1 \\
\method{}$^a$ & 61.4 & 48.1 & 62.8 & 73.4 \\
\midrule
$\Delta$ \method{}$^a$ $-$ Recent & +5.3 & +6.2 & +9.9 & $-$0.2 \\
 & {\scriptsize[+4.0, +6.7]} & {\scriptsize[+3.4, +9.0]} & {\scriptsize[+7.2, +12.6]} & {\scriptsize[$-$0.9, +0.3]} \\
$\Delta$ \method{}$^a$ $-$ Random & +0.2 & +1.6 & $-$0.7 & $-$0.2 \\
 & {\scriptsize[$-$0.8, +1.3]} & {\scriptsize[$-$1.0, +4.0]} & {\scriptsize[$-$2.6, +1.2]} & {\scriptsize[$-$0.9, +0.3]} \\
$\Delta$ \method{}$^a$ $-$ DeltaS & +1.3 & +0.9 & +2.7 & +0.3 \\
 & {\scriptsize[+0.1, +2.5]} & {\scriptsize[$-$1.6, +3.3]} & {\scriptsize[+0.3, +5.0]} & {\scriptsize[$-$0.9, +1.6]} \\
\bottomrule
\end{tabular}
\caption{Video-MME accuracy (\%) on 2B across duration splits (900 questions each, with long 30--60 min, medium 4--15 min, and short under 2 min). $^a$Uses a slightly smaller store where up to 1,020 of roughly 14,300 entries per layer were reserved for unread segment embeddings.}
\label{tab:vmme}
\end{table*}

\begin{table*}[t]
\centering
\small
\setlength{\tabcolsep}{7pt}
\begin{tabular}{lccc}
\toprule
 & Stream $\div$ & \multicolumn{2}{c}{\method{} minus} \\
\cmidrule(lr){3-4}
Benchmark subset & capacity & Recent & Random \\
\midrule
Video-MME$^b$ short & $<1$ & $-$0.2 [$-$0.9, +0.3] & $-$0.2 [$-$0.9, +0.3] \\
OVO-Bench & 1.4--1.7$^a$ & $-$1.0 [$-$2.3, +0.5] & $-$0.9 [$-$2.0, +0.2] \\
Video-MME$^b$ medium & 1.6--6 & +9.9 [+7.2, +12.6] & $-$0.7 [$-$2.6, +1.2] \\
Video-MME$^b$ long & 12--25 & +6.2 [+3.4, +9.0] & +1.6 [$-$1.0, +4.0] \\
LVBench, 30--60 min & 12--25 & +14.0 [+9.9, +18.4] & +5.9 [+2.9, +8.9] \\
LVBench, 60--90 min & 25--37 & +11.0 [+6.9, +15.1] & +4.5 [+0.9, +8.4] \\
LVBench, $>$90 min & 37--57 & +8.1 [+3.1, +13.2] & +4.2 [$-$0.3, +9.2] \\
\midrule
LVBench, all & 12--57 & +11.7 [+9.1, +14.5] & +5.1 [+3.0, +7.2] \\
\bottomrule
\end{tabular}
\caption{Stream-to-capacity ratio and paired accuracy lead of \method{} on 2B ($M{=}8{,}192$, points with 95\% intervals). Ratios estimate total visual tokens divided by one store layer's capacity. $^a$Evaluated at the median question time. $^b$Uses the slightly smaller store of Table~\ref{tab:vmme}.}
\label{tab:when}
\end{table*}

\section{Published 9B Baselines}
\label{app:reported}
Table~\ref{tab:reported} compares 9B LVBench results reported in \citet{kwon2026deltas} with those measured in our pipeline at $M{=}8{,}192$.
On the baselines both pipelines share, the published figures are 0.6 to 1.8 points lower than those of our pipeline.

\begin{table}[t]
\centering
\small
\setlength{\tabcolsep}{4pt}
\begin{tabular}{lcc}
\toprule
Method (9B) & DeltaS paper & This paper \\
\midrule
\emph{Full KV (no limit)} & \emph{55.1} & \emph{59.6}$^a$ \\
\midrule
Keep newest & 36.9 & 38.3 \\
Random, redrawn every step & 38.4 & 39.0 \\
Uniform over the stream & 37.9 & \na \\
Random, drawn once & \na & 45.8 \\
\midrule
HERMES & 37.1 & \na \\
InfiniPot-V & 38.9 & \na \\
SnapKV (streaming port)$^b$ & 40.3 & \na \\
StreamMem & 40.4 & \na \\
DeltaS & 46.0 & 47.8 \\
\midrule
\textbf{Later-use score, all layers} & \na & \textbf{54.4} \\
\bottomrule
\end{tabular}
\caption{LVBench accuracy (\%) on Qwen3.5-9B at $M{=}8{,}192$. Columns come from different evaluation pipelines and are not paired, and the DeltaS paper does not specify its answer extraction rule. $^a$1,533 questions. $^b$From a separate DeltaS table using shared temporal buckets.}
\label{tab:reported}
\end{table}

\section{Further Design Choices}
\label{app:design}
Table~\ref{tab:window} reports scoring-window ablations alongside the resulting token-age distributions on 9B, and Table~\ref{tab:other} lists additional ablations omitted from Table~\ref{tab:design}.

\begin{table*}[t]
\centering
\small
\setlength{\tabcolsep}{7pt}
\begin{tabular}{lccccc}
\toprule
 & \multicolumn{2}{c}{$\Delta$ vs.\ fixed (points)} & \multicolumn{3}{c}{Stored tokens (9B)} \\
\cmidrule(lr){2-3}\cmidrule(lr){4-6}
Scoring rule & 2B & 9B & Median age (s) & Last 10 min & First half \\
\midrule
\textbf{Fixed at window exit} & ref. & ref. & 1,715 & 18.7\% & 49.8\% \\
Accumulate, $\div$ age & $-$12.4 & $-$9.0 & 119 & 83.2\% & 7.0\% \\
 & {\scriptsize[$-$15.2, $-$9.8]} & {\scriptsize[$-$11.2, $-$6.7]} & & & \\
Accumulate, decayed & $-$5.7 & $-$2.3 & 1,002 & 34.9\% & 34.2\% \\
 & {\scriptsize[$-$7.7, $-$3.7]} & {\scriptsize[$-$4.1, $-$0.5]} & & & \\
\bottomrule
\end{tabular}
\caption{Effect of the observation window on LVBench accuracy and 9B stored-token age at video end. The 9B rows come from an earlier store version that also grouped similar tokens.}
\label{tab:window}
\end{table*}

\begin{table}[t]
\centering
\small
\setlength{\tabcolsep}{3pt}
\begin{tabular}{lc}
\toprule
Change & $\Delta$ (points) \\
\midrule
a layer's two heads share (2B) & $-$0.5 [$-$1.7, +0.6] \\
similar tokens grouped (9B) & +0.1 [$-$1.3, +1.5] \\
grouped, size-weighted read (9B) & $-$5.7 [$-$7.5, $-$3.9] \\
\bottomrule
\end{tabular}
\caption{Additional design ablations on LVBench. The 9B rows use an earlier all-layer store with one shared selection.}
\label{tab:other}
\end{table}

\section{Full KV by Model Size}
\label{app:size}
Table~\ref{tab:size} compares keeping every token against \method{} across four Qwen3.5 parameter scales on LVBench.
Only 2B is less accurate with every token kept.
On long Video-MME videos, Full KV leads 2B to pick the first option for 432 of 900 questions, even though that option is right for only 223, dropping accuracy to 41.6\% against 48.1\% for \method{}.
On short and medium videos, the two tie.

\begin{table}[t]
\centering
\small
\setlength{\tabcolsep}{3pt}
\begin{tabular}{lccc}
\toprule
Model & Full KV & \method{} & Difference \\
\midrule
0.8B & 44.5 & 43.8 & +0.6 [$-$1.6, +2.9] \\
2B & 37.6 & 44.3 & $-$6.6 [$-$9.3, $-$4.1] \\
4B & 60.2 & 56.6 & +3.6 [+1.9, +5.4] \\
9B$^a$ & 59.6 & 56.5 & +3.1 [+1.2, +5.1] \\
\bottomrule
\end{tabular}
\caption{Full KV (no memory limit) versus \method{} (early-layer store) on LVBench (accuracy \% and paired differences in points). $^a$1,533 questions across separate jobs.}
\label{tab:size}
\end{table}

\section{Segment Embeddings: Architecture and Training}
\label{app:segments}
\begin{figure*}[t]
\centering
\includegraphics[width=0.95\textwidth]{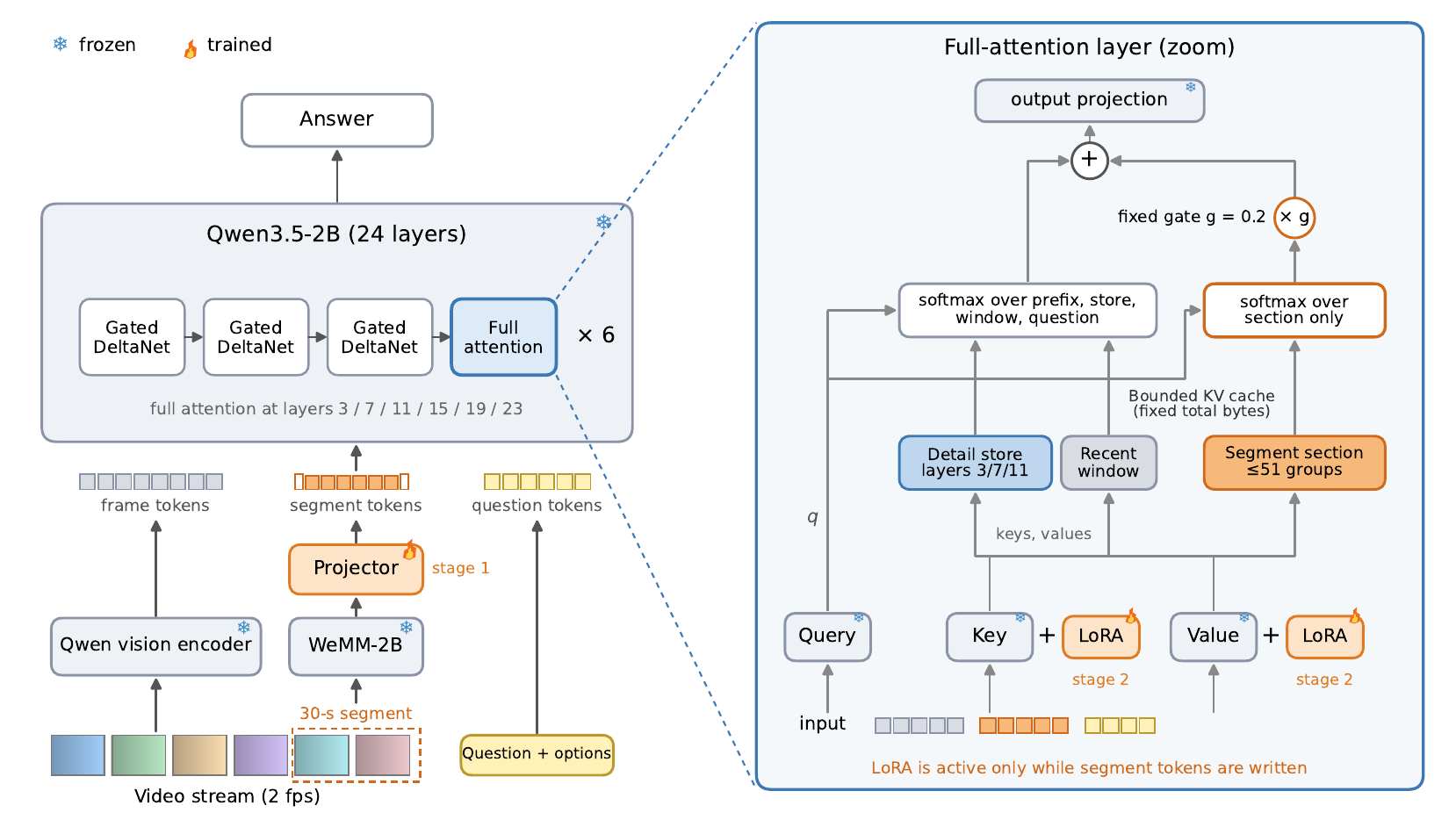}
\caption{Architecture of the segment-embedding probe analysed in \S\ref{sec:segments}. Orange components are trained while all other weights remain unchanged. Left shows the model and three input streams, and right shows one standard attention layer where the question reads the store and recent window normally and incorporates segment embeddings via a separate pass weighted by 0.2.}
\label{fig:segarch}
\end{figure*}

Figure~\ref{fig:segarch} depicts the segment-embedding probe used in \S\ref{sec:segments}.
Every 30 seconds, WeMM-Embedding-2B~\citep{tencent2026wemm}, with weights unchanged, encodes the segment's frames into a single vector.
A small trained projector maps each vector into ten input tokens for Qwen, whose keys and values are written into all six standard attention layers.
At most 51 segment embeddings are kept.
When a new one exceeds this cap, the two adjacent embeddings covering the fewest 30-second segments are merged by averaging their keys and values, preserving finer granularity for recent segments while coarsening older ones.
Their entries draw from the same memory size $M$, taking up to 510 entries per layer from the token store.
At query time, the question attends to the segment embeddings in a separate attention pass whose output is added with weight 0.2.

The projector and low-rank adapters~\citep{hu2021lora} on the key and value projections (active only while writing segment embeddings) are trained once.
We first train the projector on captions of 28,923 clips from Vript~\citep{yang2024vript}, then train the adapters on 2,221 multiple-choice questions from VideoMarathon~\citep{lin2025videomarathon}, with no data from the evaluation benchmarks.
The fusion weight 0.2 was chosen among 0.1, 0.2, and 0.4 on a 314-question LVBench subset.
Table~\ref{tab:segments} summarises the main 2B accuracy and first-option rates discussed in \S\ref{sec:segments}.

\begin{table}[t]
\centering
\small
\setlength{\tabcolsep}{4pt}
\begin{tabular}{lcc}
\toprule
Setting (2B) & Acc. (\%) & First opt. (\%) \\
\midrule
Store only$^a$ & 45.1 & 50.5 \\
+ segment embeddings & 51.5 & 28.9 \\
+ another video's embeddings & 51.6 & 29.2 \\
\bottomrule
\end{tabular}
\caption{Segment-embedding probe and video-swap control on LVBench (2B). $^a$Token store with the segment-embedding allocation removed. First opt.\ gives the share of questions answered with the first option.}
\label{tab:segments}
\end{table}

\end{document}